\documentclass[11pt]{article}

\usepackage[letterpaper,margin=1in]{geometry}
\usepackage[T1]{fontenc}
\usepackage{mathptmx}

\usepackage{amsmath,amssymb,mathtools}
\usepackage[round,authoryear]{natbib}
\usepackage{graphicx}
\usepackage{booktabs}
\usepackage{array}
\usepackage{algorithm}
\usepackage[noend]{algpseudocode}
\usepackage{subcaption}
\usepackage{xcolor}
\usepackage{microtype}
\usepackage{enumitem}
\usepackage{placeins}
\usepackage[colorlinks=true,linkcolor=black!70!blue,citecolor=black!70!blue,urlcolor=black!70!blue]{hyperref}
\usepackage[capitalise,noabbrev]{cleveref}

\numberwithin{equation}{section}
\graphicspath{{figures/}}
\setlist{itemsep=1pt,topsep=2pt}
\newcommand{\spar}{\textsc{Spar}}
\newcommand{\sparMK}[2]{\spar\ensuremath{_{#1@#2}}}
\newcommand{\topmk}{\sparMK{M}{K}}
\newcommand{\maxk}{\sparMK{1}{K}}
\newcommand{\maxat}[1]{\sparMK{1}{#1}}
\newcommand{\methodname}{\topmk}

\newcommand{\Nexp}{N}
\newcommand{\Lobj}{\mathcal{L}_{M@K}}
\newcommand{\oracleLoss}{\textit{Oracle-NLL}}
\newcommand{\margin}{\textit{prediction margin}}

\title{\textbf{Specialization Before Routing:}\\[2pt]
\Large Router-Free Competition Unlocks High Hindsight Performance in Mixture-of-Experts}

\author{So Kariyama$^{1}$ \quad Masanori Koyama$^{1}$\\[4pt]
$^{1}$The University of Tokyo}

\date{}

\begin{document}
\maketitle

\begin{abstract}
Mixture-of-Experts (MoE) was originally proposed to improve the overall performance of a model through a division of labor in which each expert handles the inputs for which it is best suited. Recent MoE-based large language models, however, have adopted this architecture primarily for its computational efficiency, training the experts jointly with sparse routers.
Previous studies have provided evidence that routed MoEs are suboptimal in terms of predictive performance; the routed expert is often not even the best predictor for the inputs assigned to them, influenced more by the inherent geometry of the hidden states.
We show that there is in fact substantial room for further improvement in expert specialization.
Through \methodname, our training procedure, we obtain a set of highly specialized experts with strong predictive ability—a set in which each expert excels over the others in its own area of expertise, and whose collective predictive ability far surpasses that of otherwise-trained expert-set when each expert is assigned optimally.
We investigate this phenomenon in both next-token prediction and downstream tasks.
Our study suggests that expert specialization can still be key to improving the performance of large language models and that substantial room remains for further research in this direction.
\end{abstract}

\begin{figure}[h]
\centering
\includegraphics[width=\linewidth]{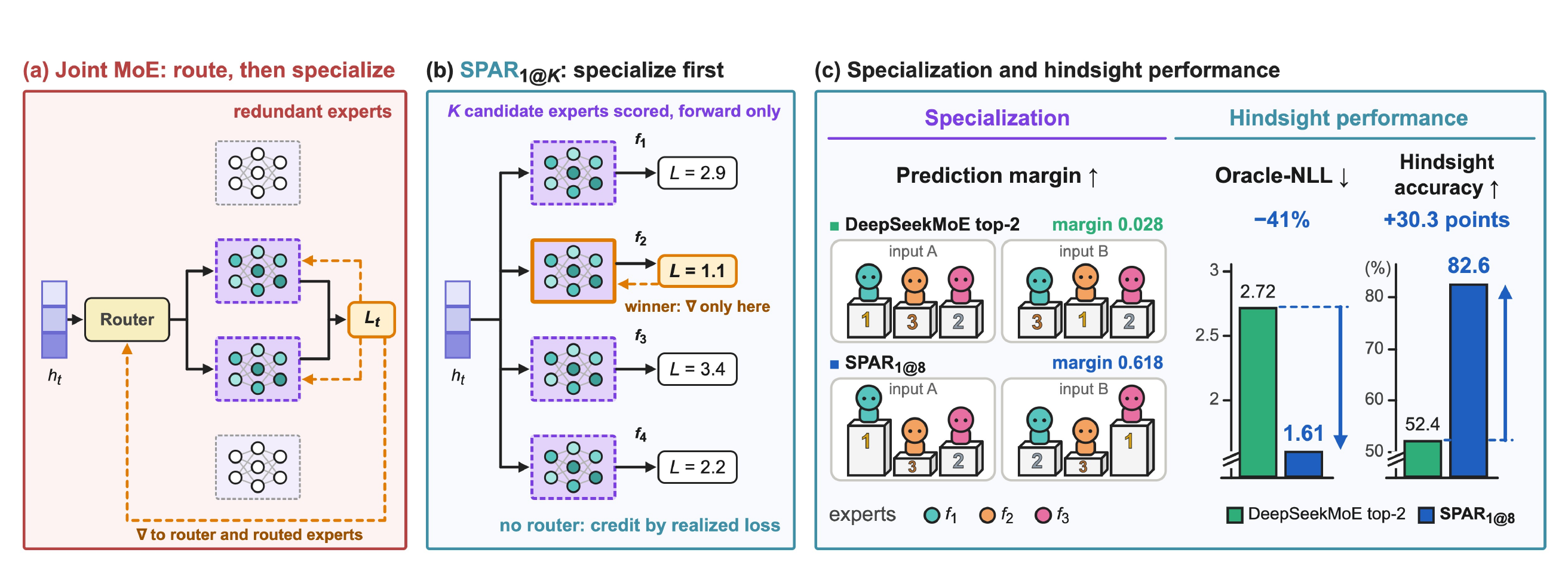}
\caption{\textbf{Overview of \spar.}
(a) In a jointly trained MoE, the router selects the experts for each token, and the gradient (orange dashed) returns to the router and to the selected experts.
(b) In \maxk, every candidate expert is executed without gradient, and only the candidate with the lowest next-token loss receives the gradient.
(c) After training, \maxat{8} attains larger \margin\ between the best and the second-best expert than DeepSeekMoE top-2, and lower next-token loss (\oracleLoss) as well as higher multiple-choice accuracy (hindsight accuracy) when an ideal router selects the best expert for every input (\cref{sec:spec,sec:perf}).}
\label{fig:ga}
\end{figure}

\clearpage
\begingroup\setlength{\parskip}{0pt}\small
\tableofcontents
\endgroup
\clearpage

\section{Introduction}
\label{sec:intro}
\paragraph{Original motivation and modern MoE.}
Mixture-of-Experts (MoE) was originally proposed to improve prediction through specialization: different experts learn to handle different subsets of the input space, so that selecting the appropriate expert for each input improves prediction~\citep{jacobs1991adaptive}.
In modern large language models, however, the emphasis has shifted toward computational efficiency.
For example, modern MoE language models often use \textit{sparse routing} to process each token with only a select number of experts, while maintaining overall predictive performance~\citep{shazeer2017outrageously,lepikhin2020gshard,fedus2021switch,dai2024deepseekmoe}.
However, up until recently, the trends had overlooked the way that the simultaneous training of the router and the experts affects the very degree of expert specialization that the original MoE sought to achieve~\citep{myth2026,routergeom2026}.
In fact, routing does more than just allocate computation; by determining which experts receive gradients from each token, it also shapes the predictive competencies that experts develop~\citep{routergeom2026}.

\paragraph{Can MoE actually provide a set of specialized experts worth selecting?}

The unfortunate fact is that routing patterns themselves---even when optimized through task loss---are not always necessarily reflective of the predictive competencies of experts; it has been reported that the routing patterns are largely determined by the geometry of the input representations~\citep{myth2026,routergeom2026}.
It is therefore of no surprise that experts formed together with such a router will be trained with less regard to the specialization based on predictive competencies; in fact, \citet{wang2026emo, reap2025, illusion2026} report that there is substantial redundancy among experts trained jointly with a router.
However, if expert selection is truly useful in improving predictive performance, different experts should have specialized advantages over different subsets of inputs.
We therefore pose a more fundamental question in the first place: ``Can MoE training produce a set of specialized experts worth selecting for better performance?''

\paragraph{Existing approaches and their limitations.}
There have been recent efforts to align the MoE with the very purpose of specialization, although not necessarily employing it to improve overall performance.
These approaches have sought to encourage expert specialization through auxiliary objectives or predefined domains.
\citet{qiu2025demons,guo2025advancing,synergistic2026,edl2026} introduced auxiliary objectives that promote properties such as balanced utilization or representational diversity, while domain-based approaches such as  \citet{li2022btm,sukhbaatar2024btx,shi2025flexolmo,morrison2026bar} assign experts to predetermined subsets of data.
These approaches have succeeded in improving the performance modestly.
In this paper, we aim to explore how much further more we can potentially push the limit of performance through specialization.

\paragraph{Our approach: Specialization Before Routing.}
In this work, we seek a set of specialized experts with high predictive ability.
For this purpose we explore \textit{\textbf{Specialization Before Routing}} (\spar), a router-free strategy that forms experts through direct \emph{competition} on the task loss.
In \methodname\ several experts are evaluated on the same training token and only those with the lowest losses are updated (\cref{fig:ga}).
More particularly, given the total number of $\Nexp$ experts, \methodname\ evaluates randomly sampled $K \leq \Nexp$ \textit{candidate} experts on each training token against the true next token, and updates only the $M$ candidates with the lowest losses.
This way, the case of $M=1$ (\maxk) is the winner-take-all credit assignment, whereas $M=K$ updates all candidate experts simultaneously.

\paragraph{Main findings: \methodname\ forms specialized experts worth selecting.}
With \methodname, we succeed in finding a set of experts that can achieve high performance through specialization.
In particular, in eight-expert SmolLM2-135M models trained on the same 10M tokens, the experts formed by \maxat{8} differ from the experts trained under the conventional, jointly trained routers in two respects:

\begin{enumerate}
\item \noindent\textit{\maxat{8} forms experts with complementary predictive strengths.}
The \margin, which is the relative gap between the losses of the best and the second-best expert on a held-out token, is about 22 times that of DeepSeekMoE top-2 (\cref{sec:spec}).
\item \noindent\textit{\maxat{8} improves the hindsight performance substantially relative to the experts trained with a router.}
Here, hindsight performance, although not available at inference, is the performance of the MoE when an ideal router selects, for every input, the expert with the best prediction.
More particularly, the \oracleLoss,
the hindsight performance in the context of next-token prediction,
is 41\% lower for \maxat{8} than for DeepSeekMoE top-2,
and the average hindsight accuracy on six multiple-choice
benchmarks is also $30.3$ points higher (\cref{sec:perf}).
\end{enumerate}

Altogether, these results reveal the existence of a set of experts that achieves high performance through specialization.
We will discuss the properties of the so-found specialized set of experts, and investigate the process of their formation.

\section{Related Work}
\label{sec:related}

\paragraph{Routing in sparse MoEs was originally developed for computational efficiency.}
As mentioned in the introduction, despite the original aim of MoE in machine learning~\citep{jacobs1991adaptive}, the MoE with sparse routing in language models has been developed to scale model capacity at a fixed computational cost.
This approach makes inference computationally efficient by introducing sparsely gated layers that activate only a few experts per token~\citep{shazeer2017outrageously}.
In the course of this development, it has been found that, when sparsely routed MoEs are applied naively, the routing tends to collapse onto the same few experts~\citep{shazeer2017outrageously,routergeom2026}.
Such routing collapse undermines the computational
benefits of using multiple experts, even when they
are distributed across devices.
For this reason, routing methods introduce regularization, such as an auxiliary load-balancing loss~\citep{shazeer2017outrageously}, and later methods balance the load by other means~\citep{lewis2021base,zhou2022expertchoice,wang2024lossfree}. Some of them seek to better balance expert utilization by not training a dedicated router at all~\citep{liu2026routingfree,mohamud2026selfrouting}.
The design criteria of sparse routing have thus been largely computational, focusing on how many experts each token uses and how evenly tokens are distributed among experts, rather than whether experts differ in their predictive capabilities (specialization), which was the original aim of MoE~\citep{jacobs1991adaptive}.

\paragraph{Routed MoEs show limited predictive specialization.}
In spite of such a computational motivation, routing is commonly based on the assumption that it is capable of yielding specialized experts~\citep{illusion2026}.
However, \citet{causalaudit2026} indicate that the predictive advantage of each expert over other experts is small in routed MoEs, although the scope of this evidence is limited to the early layers.
Extending this evidence, we too find in our experiments that the experts trained jointly with a router have nearly identical losses on each token in the final layer (\cref{sec:spec}).
A reported cause of this uniformity is that, for common linear gating mechanisms, routing decisions are largely determined by hidden-state geometry~\citep{myth2026}, and the influence of the router on experts grows over the token history in a mechanism known as \textit{geometric coupling}~\citep{routergeom2026}.
These studies suggest the difficulty of linking the specialization with the predictive capability of the conventionally routed MoEs.

\paragraph{Existing approaches to expert specialization.}
Meanwhile, the research genre of promoting expert specialization itself has largely followed three directions.
The first is the orthogonality-based approach, which promotes specialization by introducing orthogonality constraints or auxiliary losses that reduce overlap among experts in the weight or representation space.
This approach includes, for example, OMoE~\citep{liu2023omoe} and Advancing Expert Specialization for Better MoE~\citep{guo2025advancing}.
The second is the predefined-domain approach, which partitions the training data into predefined domains and trains individual experts to specialize in different domains. Works such as Branch-Train-Merge~\citep{li2022btm} and FlexOlmo~\citep{shi2025flexolmo} fall into this category.
The third is the activation-based approach, which uses the magnitude of an expert's internal activations in response to a given input as a proxy for its specialization for that input and routes inputs to experts accordingly.
This approach includes Autonomy-of-Experts~\citep{lv2025aoe} and CompeteSMoE~\citep{pham2024competesmoe}.
Although these approaches encourage experts to differ from one another, they do not directly address the aforementioned lack of differentiation in predictive loss among experts. Their notions of specialization are still based on expert usage distributions, activation magnitudes, or separation in representation or weight space, none of which necessarily translates into specialization in predictive performance.

\paragraph{Loss-based credit assignment.}
On the other hand, several studies, like ours, explored ways to assign learning credit to individual predictors based on their predictive performance.
Outside the context of MoEs in large language models, a representative example is Multiple Choice Learning (MCL), in which multiple predictors compete on each training example and only the predictor with the lowest loss is updated~\citep{guzmanrivera2012mcl,lee2016smcl,perera2024amcl}.
In close relation to our work, \citet{letzelter2026loramcl} extend MCL to language
modeling through LoRA-MCL, in which multiple LoRA
adapter sets compete based on sequence-level
predictive loss.
\citet{letzelter2026loramcl} use this mechanism to increase the range of functionality of the set of adapters as a whole.  
Similar principles have been explored in reinforcement learning, where methods based on order-statistic objectives, such as Best-of-$K$ and Max@$K$, sample $K$ rollouts and assign learning credit to the best-performing one~\citep{parmas2026ordergrad,onoda2026multiaxis,takashiro2026maxk}.
While these approaches have largely been studied outside the context of sparse MoEs, recent studies on sparse MoEs too have also begun to incorporate predictive performance directly into the routing process.
\citet{misrouted2026} demonstrate that trained MoEs admit alternative routing paths that achieve lower predictive loss under the same computational budget, and update only the router while keeping the experts frozen.
\citet{nahshan2026ceguided} propose a training method that trains the router so that its affinity scores better align with the next-token prediction loss.
In finding the high-performance experts specialized for each token, we deploy in this work an MCL-type strategy akin to \citet{letzelter2026loramcl}.
Instead of the coverage of the output, however, we focus in this study the relation between predictive performance and specialization, and evaluate the experts based on the hindsight predictive ability of the experts as well as a specialization metric based on prediction, as we will articulate in Section \ref{sec:metric-oracle}.

\paragraph{Measures of specialization.}
Thus far, we have discussed the literature on various procedures for training the experts; because our goal is to construct a strong set of specialized experts, we also need to discuss how to measure the degree of specialization among the trained experts. In previous studies, specialization has been defined through the following three major criteria.

\begin{enumerate}[label=(\arabic*), leftmargin=*, itemsep=0pt, topsep=2pt]
  \item \textbf{Token assignment patterns of a trained router.}
  Recent studies such as \citet{dbes2026,routingtestbed2026} measured specialization by the degree of alignment between expert routing patterns and predefined domain labels.
  \citet{geoasym2026} also studied how well the experts' routed assignments are clustered in the hidden state space.
  \item \textbf{Parameters of the experts.}
  \citet{closerlook2024,disconnect2026} measured the specialization by the orthogonality amongst the set of experts in the weight space.
  \item \textbf{Function of each expert.}
  Some studies define expert specialization through activation patterns and the average dominant directions of Jacobians~\citep{closerlook2024,geoasym2026,expertstrikes2026}.
\end{enumerate}

Type (1) has been a popular choice of specialization measure in recent studies: works such as ST-MoE~\citep{zoph2022stmoe} and OLMoE~\citep{muennighoff2024olmoe} report specialization in this context.
However, this measure has been reported to have no direct link to predictive performance. For instance, multiple studies report that a clean separation of predefined domains by the router need not coincide with an advantage in prediction~\citep{illusion2026,dbes2026,routingtestbed2026}.
Moreover, these three criteria are not necessarily mutually consistent; for example, even if a pair of experts are distant from each other in parameter space, their activation patterns may be similar given the same input.
On the other hand, more recent measures of specialization fall outside the three categories above, and align more closely with our goal.
These works measure specialization by evaluating how predictive performance changes under counterfactual routing~\citep{misrouted2026} or by ruling out the selection of a specific expert in routing~\citep{modularity2026,causalaudit2026}.
We adopt the philosophy of these works and use the measure of specialization detailed in \cref{sec:metrics}.

\section{Preliminaries}
\label{sec:setup}
Before we begin, we describe the basic structure of an MoE layer and formalize the predictive loss associated with each expert (\cref{sec:setup-model}).
We then introduce two metrics central to this study: predictive specialization and hindsight performance (\cref{sec:metrics}).
See \cref{tab:notation} for a summary of the notation used throughout this paper.

\begin{table}[h]
\centering
\caption{\textbf{Notation.}}
\label{tab:notation}
\small
\renewcommand{\arraystretch}{1.12}
\begin{tabular}{@{}l>{\raggedright\arraybackslash}p{0.64\linewidth}@{}}
\toprule
Symbol & Meaning \\
\midrule
$x=(x_1,\dots,x_T)$
& token sequence; $x_{\le t}$ denotes its prefix up to position $t$,
and $y_{t+1}=x_{t+1}$ denotes the next token \\
$T$
& sequence length \\
$t$
& token position within a sequence \\
$N_{\mathrm{tok}}$
& number of prediction targets in a training batch \\
$N_{\mathrm{eval}}$
& number of held-out tokens used for evaluation \\
$i$
& token instance index across sequences \\
\midrule
$\Nexp$
& number of experts per MoE layer \\
$e$
& expert index ($1\le e\le\Nexp$) \\
$f_{\theta_e}$
& expert $e$ with parameters $\theta_e$ \\
$\mathcal{L}_{t,e}(\theta),\ \mathcal{L}_{i,e}(\theta)$
& per-expert predictive loss (\cref{eq:loss}),
indexed by token position $t$ or token instance $i$ \\
$r$
& expert rank by predictive loss, in ascending order \\
$\bar g_r$
& prediction margin between the $r$-th and
$(r+1)$-th best experts (\cref{eq:relative-margin}) \\
$\mathcal{L}_{\mathrm{oracle}}$
& oracle NLL (\cref{eq:oracle}) \\
\midrule
$K$
& number of candidate experts evaluated per token
($1\le K\le\Nexp$) \\
$M$
& number of candidates receiving training credit per token
($1\le M\le K$) \\
$\mathcal{C}_K(i)$
& sampled set of $K$ distinct candidate experts for token $i$ \\
$\mathcal{S}_M(i)$
& set of the $M$ candidates with the lowest losses on token $i$
(\cref{eq:select}) \\
$e^\star_i$
& selected expert when $M=1$ (\cref{eq:select}) \\
\bottomrule
\end{tabular}
\end{table}

\subsection{Model and Loss}
\label{sec:setup-model}
\label{sec:setup-loss}

\paragraph{Language model with an MoE layer.}
Given a token sequence $x=(x_1,\dots,x_T)$,
a Transformer language model $p_\theta$ maps each prefix
$x_{\le t}$ to a probability distribution over the next
token $y_{t+1}=x_{t+1}$.

We consider Transformer language models in which
selected feed-forward layers are replaced with MoE layers.
Each MoE layer comprises $\Nexp$ SwiGLU experts.
Each expert is parameterized as
\begin{equation}
  f_{\theta_e}(h) \;=\;
  W^{e}_{\mathrm{down}}
  \bigl(
    \mathrm{SiLU}(W^{e}_{\mathrm{gate}}h)
    \odot W^{e}_{\mathrm{up}}h
  \bigr),
  \qquad
  \theta_e=
  \{W^{e}_{\mathrm{gate}},W^{e}_{\mathrm{up}},W^{e}_{\mathrm{down}}\},
  \label{eq:expert}
\end{equation}
where $h$ is the normalized input to the
feed-forward module at a given token position.
We primarily consider this MoE architecture
throughout the study.

\paragraph{Per-expert predictive loss.}
Our primary task is next-token prediction.
We first consider the case of a single MoE layer.
Applying expert $e$ at position $t$ means using
its output as the feed-forward output at that position,
with the usual residual connection and normalization
operations in place.
Since our goal is to form a set of specialized experts
with strong predictive capabilities, we focus on
the predictive performance of each expert at each
token position.
We therefore define the predictive loss of expert $e$
at position $t$ as
\begin{equation}
  \mathcal{L}_{t,e}(\theta)
  \;=\;
  -\log p_\theta\!\left(
    y_{t+1}\mid x_{\le t};
    \ \text{expert } e \text{ applied at } t
  \right).
  \label{eq:loss}
\end{equation}
We also use this loss as the basis for measuring
expert specialization (\cref{sec:metrics}).

\subsection{Measuring Specialization and Hindsight Performance}
\label{sec:metrics}

In this paper, we seek to understand the extent to which expert
specialization can improve the predictive performance of MoEs.
Assessing this potential requires measuring both the degree
of specialization among experts and the predictive
performance attainable through appropriate expert selection.
We therefore introduce two measures: specialization and
hindsight performance.

\paragraph{Predictive specialization.}
As discussed in \cref{sec:related},
differences in expert parameters or representations do not
necessarily translate into differences in predictive performance.
We therefore quantify specialization directly by comparing
the predictive losses of individual experts on the same input.
In doing so, for each of the $N_{\mathrm{eval}}$ held-out tokens,
indexed by $i$, we order the predictive losses of the
$\Nexp$ experts as follows:
\begin{equation*}
    \mathcal{L}_{i,(1)}
    \le \mathcal{L}_{i,(2)}
    \le \cdots
    \le \mathcal{L}_{i,(\Nexp)}.
\end{equation*}

Based on this ranking, we define the mean relative difference in predictive loss between the $r$-th and $(r+1)$-th
best experts as
\begin{equation}
    \bar g_r =
    \frac{1}{N_{\mathrm{eval}}}
    \sum_{i=1}^{N_{\mathrm{eval}}}
    \frac{
      \mathcal{L}_{i,(r+1)}-\mathcal{L}_{i,(r)}
    }{
      \mathcal{L}_{i,(r+1)}+\mathcal{L}_{i,(r)}
    },
    \qquad 1\le r<\Nexp.
  \label{eq:relative-margin}
\end{equation}

We refer to this measure as \margin.
In our main experiments, we focus on $\bar g_1$,
the margin between the best and second-best experts.
A large margin indicates that the best expert has
a substantial predictive advantage over the second-best
expert.
However, specialization also requires different experts
to excel on different inputs.
We therefore examine the distribution of the best
expert across inputs to assess the complementarity
of their predictive strengths.

\paragraph{Hindsight performance.}
\label{sec:metric-oracle}

However, differences in predictive performance
among experts do not guarantee strong predictive
performance for the expert pool as a whole.
We therefore define hindsight performance as the predictive
performance achieved when an oracle router selects the
best expert for each input.
More particularly, for next-token prediction, we measure the hindsight
performance as the mean of the minimum predictive losses
across experts for each token:
\begin{equation}
    \mathcal{L}_{\mathrm{oracle}}
    =
    \frac{1}{N_{\mathrm{eval}}}
    \sum_{i=1}^{N_{\mathrm{eval}}}
    \min_e \mathcal{L}_{i,e}.
  \label{eq:oracle}
\end{equation}
We refer to \cref{eq:oracle} as \oracleLoss.
This value provides a lower bound on the predictive loss attainable
from a given expert pool under single-expert selection
for each token.
For downstream multiple-choice tasks, we select the
best expert at each token position of the correct
answer and use the resulting expert assignments to
score all answer choices.
We refer to the resulting accuracy as
\emph{hindsight accuracy}.
Further details are provided in \cref{app:evaluation}.

Since both hindsight metrics rely on ground-truth
information for expert selection, neither directly measures
inference-time performance.
Instead, they quantify the predictive potential of the
trained expert pool independently of the router's ability
to select the appropriate experts.

\section{\texorpdfstring{\methodname}{SPAR M@K}
for Finding a Strong Set of Specialized Experts}
\label{sec:algorithm}
\label{sec:method}
\label{sec:maxk}
To find a set of specialized experts with strong
predictive capabilities, we depart from the conventional
approach in which a learned router determines
which experts receive gradients.
Our procedure, \topmk, assigns \emph{credit}
(i.e., task-loss gradients) according to each
candidate expert's realized next-token loss.
For each training token, it compares $K$ candidates and updates only the $M$ lowest-loss experts, thereby making the predictive performance itself the criterion for the formation of experts.\footnote{The name follows order-statistic objectives in policy optimization, where Max@$K$ and Top-$M$@$K$ train on the best of $K$ sampled rollouts~\citep{parmas2026ordergrad,onoda2026multiaxis}. \topmk\ applies the same order statistic along the expert axis, over $K$ candidate experts for one token rather than over $K$ samples for one prompt.}
In this section, we first describe the credit assignment of \methodname\ for a single MoE layer (\cref{sec:alg-credit}), and discuss the roles of $K$ and $M$ (\cref{sec:alg-vary}) therein.
The extension to multiple MoE layers is presented in
\cref{app:path-vs-layer}.

\subsection{Task-Loss-Based Credit Assignment}
\label{sec:alg-credit}

\begin{figure}[h]
\centering
\includegraphics[width=0.72\linewidth]{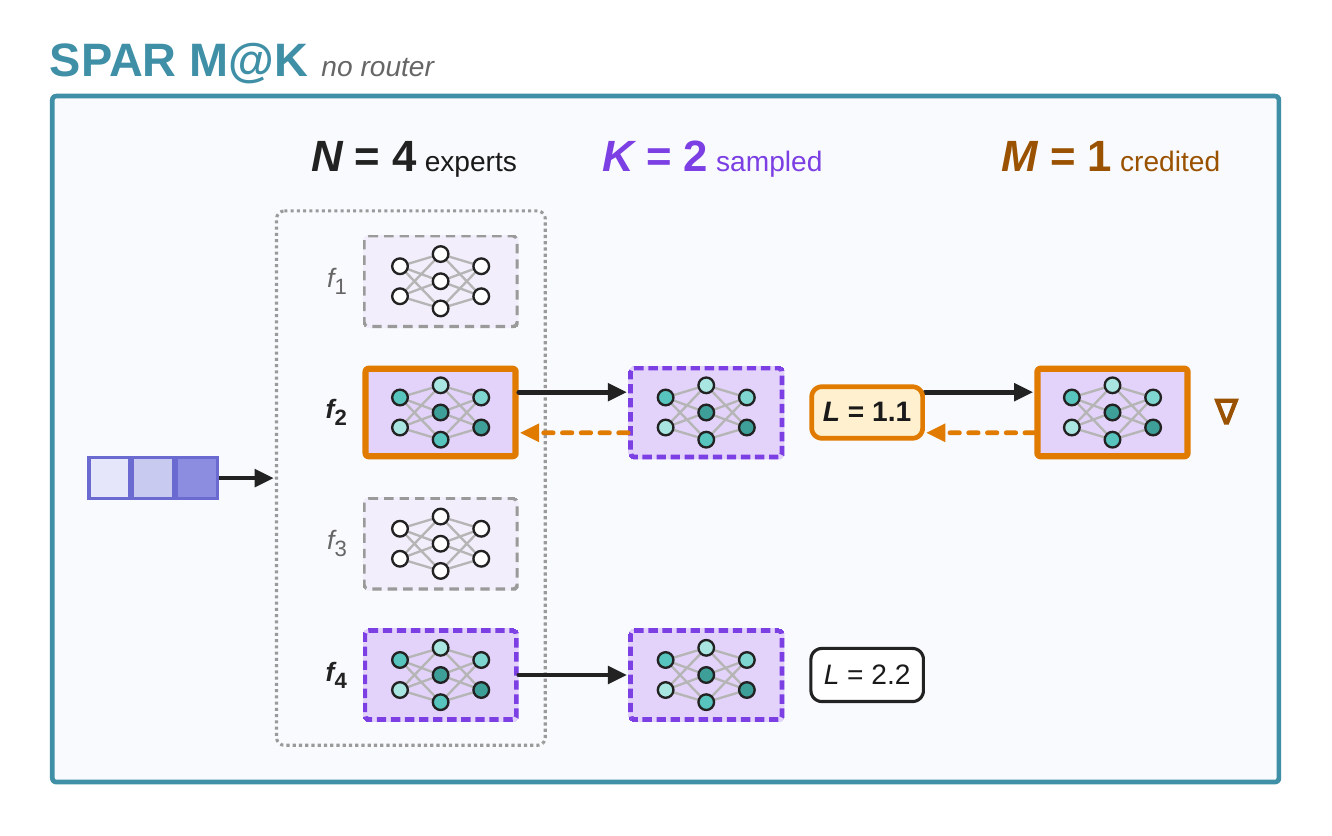}
\caption{\textbf{Example of \methodname\ with $\Nexp=4$, $K=2$ and $M=1$.}
For each training token, $K=2$ of the $\Nexp=4$ experts are sampled as candidates (purple), and the next-token loss $\mathcal{L}$ is computed for each expert.
Only the $M=1$ candidate with the lowest loss is credited (orange) and receives the gradient (dashed arrow).
No computation is done for the experts that are not sampled (gray).}
\label{fig:nkm}
\end{figure}

For each token, \topmk\ samples candidate experts, compares their predictive losses, and assigns gradients only to the selected candidates.
\Cref{fig:nkm} illustrates this procedure with $\Nexp=4$, $K=2$ and $M=1$.

\paragraph{Candidate sampling.}
For each training token $i$, we sample a set $\mathcal{C}_K(i)$ of $K$ distinct experts from the $\Nexp$ available experts.
Candidates are sampled uniformly without replacement,
independently of the input and expert parameters,
so each expert has probability $K/\Nexp$ of entering
the candidate set.

\paragraph{Loss-based selection.}
Using the per-expert loss $\mathcal{L}_{i,e}(\theta)$ of \cref{eq:loss}, we select the $M$ candidates with the lowest realized next-token losses, that is,
\begin{equation}
  \mathcal{S}_M(i) \;=\; \operatorname*{arg\,min}_{S\subseteq\mathcal{C}_K(i),\ |S|=M}\ \sum_{e\in S} \mathcal{L}_{i,e}(\theta).
  \label{eq:select}
\end{equation}
For $M=1$, this reduces to winner-take-all selection, $\mathcal{S}_1(i)=\{e^\star_i\}$ with $e^\star_i=\arg\min_{e\in\mathcal{C}_K(i)}\mathcal{L}_{i,e}(\theta)$.
Selection is based directly on the next-token
prediction loss and requires neither a learned
router nor an auxiliary specialization objective.

\paragraph{Training objective.}
After the selection, the selected experts receive the task-loss gradients.
For a batch of $N_{\mathrm{tok}}$ prediction targets, we minimize the mean loss over the selected token--expert pairs, given by
\begin{equation}
  \Lobj(\theta) \;=\; \frac{1}{N_{\mathrm{tok}}\,M}\sum_{i=1}^{N_{\mathrm{tok}}}\sum_{e\in\mathcal{S}_M(i)} \mathcal{L}_{i,e}(\theta).
  \label{eq:obj}
\end{equation}
The selected sets $\mathcal{S}_M(i)$ are held fixed
during backpropagation, so each expert receives
task-loss gradients only from the tokens for which
it is among the $M$ best candidates.
For $M>1$, the objective in \cref{eq:obj} averages individual expert losses rather than the loss of a mixture of predictions.
See \cref{alg:maxk} for the algorithmic description of our credit assignment rule.

\begin{algorithm}[h]
\caption{\textbf{One training step of \topmk\ with one MoE layer in the final block.}}
\label{alg:maxk}
\begin{algorithmic}[1]
\setlength{\itemsep}{1pt}
\setlength{\parsep}{0pt}
\Require expert parameters $\{\theta_e\}_{e=1}^{\Nexp}$; batch of $N_{\mathrm{tok}}$ prediction targets indexed by $i$
\Require $1\le M\le K\le\Nexp$; a candidate sampler; an optimizer

\par\addvspace{0.3\baselineskip}
\Statex \textbf{Screening} \textit{(no gradients)}
\For{$i=1,\dots,N_{\mathrm{tok}}$}
  \State $\mathcal{C}_K(i)\gets$ sample $K$ distinct experts
  \For{$e\in\mathcal{C}_K(i)$}
    \State $s_{i,e}\gets \mathcal{L}_{i,e}(\theta)$ \Comment{expert $e$ applied}
  \EndFor
  \State $\mathcal{S}_M(i)\gets$ the $M$ candidates with the lowest $s_{i,e}$
\EndFor

\par\addvspace{0.3\baselineskip}
\Statex \textbf{Replay} \textit{(with gradients)}
\State clear accumulated gradients
\For{each $(i,e)$ with $e\in\mathcal{S}_M(i)$}
  \State $\ell_{i,e}\gets \mathcal{L}_{i,e}(\theta)$ \Comment{recompute the selected loss}
\EndFor
\State $\mathcal{L}\gets
\frac{1}{N_{\mathrm{tok}}\,M}
\sum_{i=1}^{N_{\mathrm{tok}}}
\sum_{e\in\mathcal{S}_M(i)}\ell_{i,e}$
\State backpropagate $\mathcal{L}$,
holding all $\mathcal{S}_M(i)$ fixed
\State take one optimizer step on $\{\theta_e\}_{e=1}^{\Nexp}$
\end{algorithmic}
\end{algorithm}

\paragraph{A note on computational cost.}
With one MoE layer in the final block, each token
requires $K$ gradient-free candidate evaluations
and $M$ gradient-tracked re-evaluations, followed
by backpropagation through the selected candidates.
Increasing $K$ expands the comparison without
increasing the number $M$ of credited experts.
Further details on computational cost are provided
in \cref{app:compute}.

\subsection{The Roles of $K$ and $M$ in the Design of \texorpdfstring{\methodname}{SPAR M@K}}
\label{sec:alg-vary}
We now discuss the roles of the two hyperparameters of \methodname, namely $K$ and $M$.
$K$ determines the number of experts competing for each token, while $M$ determines how many of the competing experts receive training credit.
In this study, we focus primarily on the $M=1$ regime.
This is because, when $M>1$, multiple experts are trained to predict the same next token given the same input, which interestingly leads to group-wise rather than individual specialization and reduces hindsight performance (\cref{sec:m-coupling}).
Our main experiments use $M=1$ and $K=\Nexp$.
To assess how these choices affect expert formation, we vary $K$ and $M$ in the ablation studies of \cref{sec:k-ablation,sec:m-coupling}, respectively.

\section{Experimental Setup}
\label{sec:experiments}
We conduct experiments to investigate whether we can find
a set of experts that can achieve high predictive performance
through specialization.
Here, we describe the training setup (\cref{sec:settings})
and evaluation protocol (\cref{sec:eval-settings}).

\subsection{Training Setup}
\label{sec:settings}

\paragraph{Model architecture.}
We use pretrained SmolLM2-135M~\citep{allal2025smollm2} and GPT-2 models.
We conduct our main experiments on SmolLM2-135M
and report additional results on GPT-2 in \cref{app:gpt2}.

For \methodname, we construct MoE models
following the sparse upcycling approach~\citep{komatsuzaki2023upcycling}.
In the single-layer experiments, we replace the
feed-forward layer of the final Transformer block
with an MoE layer.
We initialize each expert with a copy of the original
feed-forward weights, perturbed by independent small
Gaussian noise (\cref{app:architecture}).
We train only the expert parameters.
We fix $\Nexp=8$ throughout this study unless otherwise stated.

\paragraph{Training data.}
We use a 100k-document sample of FineWeb-Edu~\citep{penedo2024fineweb}.
In the single-layer comparisons, we train all methods
on the same 10M tokens and use disjoint validation
and test sets for evaluation.
Further training details are provided in
\cref{app:training-settings}.

\paragraph{Methods to compare.}
We compare five existing methods:
Joint MoE, DeepSeekMoE~\citep{dai2024deepseekmoe},
Self-Routing~\citep{mohamud2026selfrouting},
Autonomy-of-Experts (AoE)~\citep{lv2025aoe},
and Routing-Free MoE~\citep{liu2026routingfree}, based on the evaluation protocol that we articulate in the next section.
We adapt each method to our common experimental setting
while preserving its defining mechanisms (\cref{app:baselines}).

\subsection{Evaluation Protocol}
\label{sec:eval-settings}

For \textit{next-token prediction}, we evaluate the experts
using the \margin\ and \oracleLoss\ defined in
\cref{sec:metrics}.
For \textit{downstream evaluation}, we use six
multiple-choice benchmarks, namely
HellaSwag~\citep{zellers2019hellaswag},
ARC-Easy and ARC-Challenge~\citep{clark2018arc},
PIQA~\citep{bisk2020piqa},
Winogrande~\citep{sakaguchi2020winogrande}
and OpenBookQA~\citep{mihaylov2018openbookqa}.
We measure the hindsight accuracy (\cref{sec:metrics})
in a zero-shot setting, without benchmark-specific
fine-tuning or in-context examples.
Further details of the evaluation protocol are provided
in \cref{app:evaluation}.

\section{Results}
\label{sec:results}
Using \methodname, we first demonstrate the existence of a set of experts that achieves high predictive performance through a division of labor. We show how the obtained experts specialize on different inputs (\cref{sec:spec}) and evaluate the hindsight performance attainable by selecting the best expert for each input (\cref{sec:perf}).
We then examine how the choices of $K$ and $M$ affect the specialization that emerges during training (\cref{sec:k-ablation,sec:m-coupling}).

\FloatBarrier
\subsection{Specialization: Differences in Experts' Predictive Strengths}
\label{sec:spec}
\label{sec:usage}
\label{sec:conv-metrics}

\begin{figure}[h]
\centering
\includegraphics[width=\linewidth]{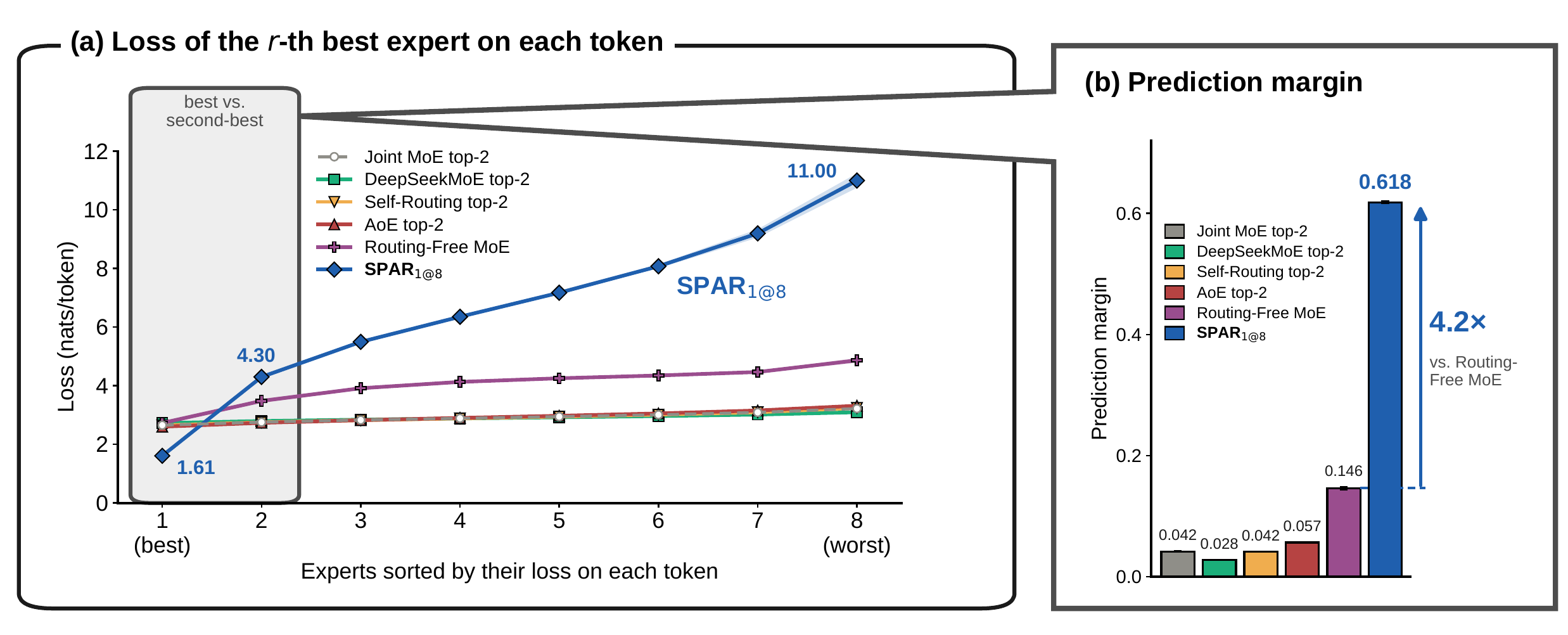}
\caption{\textbf{Predictive specialization of
experts formed by existing MoE training methods and
\maxat{8}.}
(a) Mean predictive loss of the $r$-th best
expert, with experts ranked in ascending order of
predictive loss on each token. A steeper slope indicates greater differences
in predictive performance among experts.
(b) \margin\ between the best and second-best experts
(\cref{eq:relative-margin}).
Both panels compare Joint MoE top-2, DeepSeekMoE top-2,
Self-Routing top-2, AoE top-2, Routing-Free MoE,
and \maxat{8}.}
\label{fig:method-diagnostics}
\end{figure}

With regard to specialization, \methodname\
creates token-level differences in predictive
performance among the experts.
While predictive losses vary little across expert
ranks for most existing methods, they vary substantially
under \methodname\ (\cref{fig:method-diagnostics}a).
Comparing the \margin\ defined in \cref{eq:relative-margin}
across methods, we find that \methodname\
produces a large gap between the predictive performance
of the best and second-best experts, thereby
increasing the task-relevant merit of selecting the
appropriate expert
(\cref{fig:method-diagnostics}b).
Its \margin\ is approximately 4.2 times that of
Routing-Free MoE~\citep{liu2026routingfree}, which achieves
the largest margin among the baselines.

We note that the large \margin\ reported above
does not arise from the dominance of a single expert
across tokens.
Rather, the identity of the best expert varies
across tokens, with each expert winning close to
12.5\% of the tokens across training seeds.
In other words, we observe no winner collapse.
Taken together, these results demonstrate that
\methodname\ can form a set of experts with
complementary predictive strengths.
We further examine how the predictive specialization
we discover in our study relates to the geometry of the learned experts
in \cref{app:geometric-properties}.

\FloatBarrier
\subsection{Hindsight Performance: The Potential Predictive Capability of the Expert Set}
\label{sec:perf}

\label{sec:nl}
\begin{figure}[h]
\centering
\includegraphics[width=\linewidth]{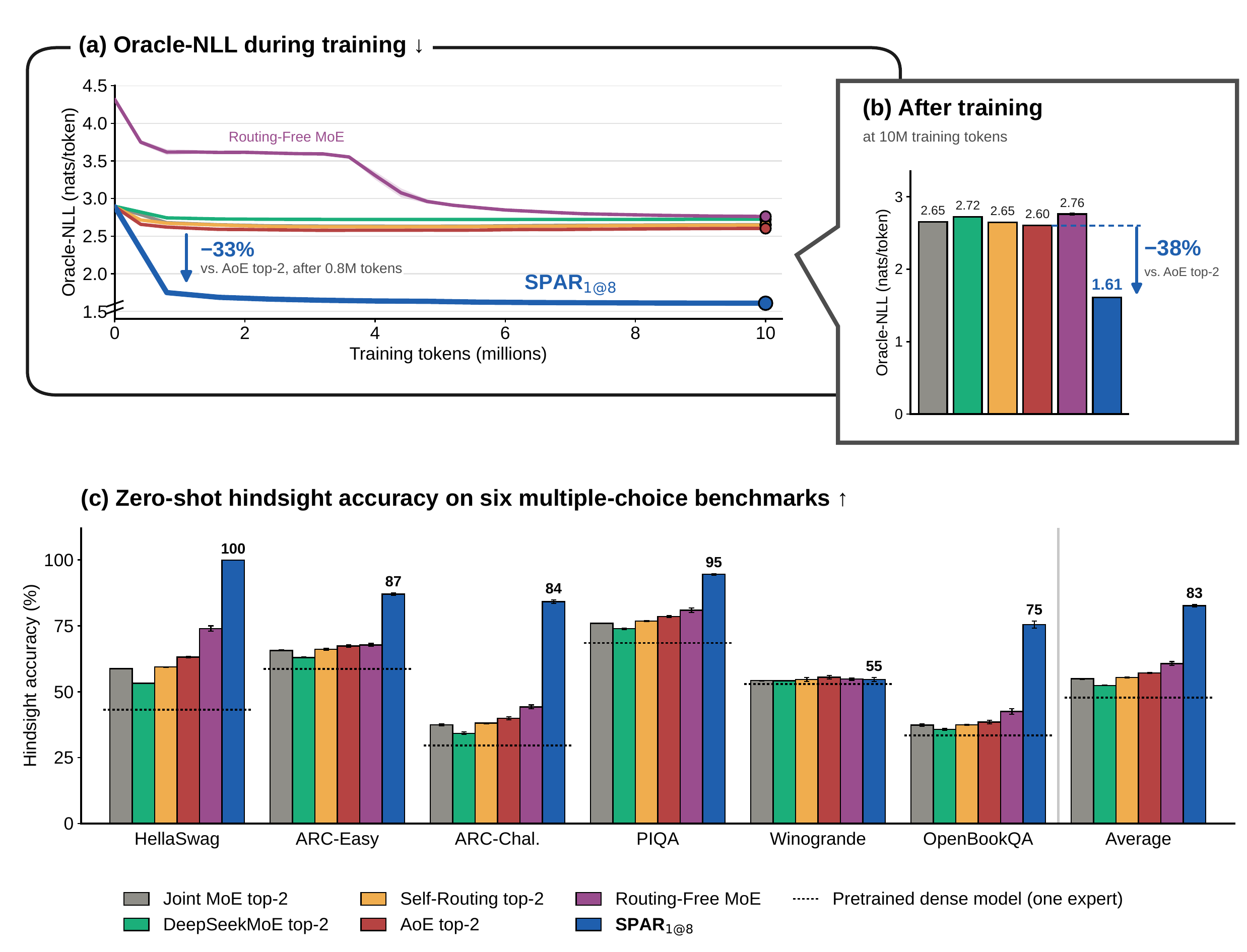}
\caption{\textbf{Hindsight performance of
existing MoE training methods and \maxat{8}.}
(a) \oracleLoss\ on the validation set during training.
(b) \oracleLoss\ at the end of training.
(c) Zero-shot hindsight accuracy of
the six methods and the pretrained dense
model (dotted lines) on six multiple-choice benchmarks
and their macro-average.
Hindsight accuracy is measured under the same oracle
expert selection procedure for each question
(\cref{sec:metrics}).
All models are evaluated without
benchmark-specific training or in-context examples.}
\label{fig:hindsight-performance}
\end{figure}

We now show that the specialized experts
obtained in the previous section also achieve
substantially higher hindsight performance than
the expert sets found in the way of previous literatures
(\cref{fig:hindsight-performance}).

Indeed, when the best expert is selected for each token,
the expert set formed by our method achieves
substantially lower predictive loss than those
formed by the baselines (\cref{fig:hindsight-performance}b).
After training, the \oracleLoss\ of \methodname\
is 38\% lower than that of AoE top-2~\citep{lv2025aoe},
the best-performing baseline in terms of hindsight performance.
This advantage emerges early and
persists throughout training
(\cref{fig:hindsight-performance}a).
After only 0.8M training tokens, experts formed by \methodname\
already achieve an \oracleLoss\ 33\% lower than that
of AoE top-2.

\label{sec:downstream}%
Beyond next-token prediction, we evaluate
downstream multiple-choice tasks and observe similarly
high hindsight performance
(\cref{fig:hindsight-performance}c).
\methodname\ achieves a macro-average hindsight
accuracy of 83\% across the six benchmarks, exceeding that of
all baselines.

\subsection{Effects of $K$ and $M$}
\label{sec:km-effects}
Now that we found a set of experts that simultaneously
achieves specialization and high hindsight performance,
we examine how these results depend on the
choices of $K$ and $M$ in \methodname.

\begin{figure}[h]
\centering
\includegraphics[width=\linewidth]{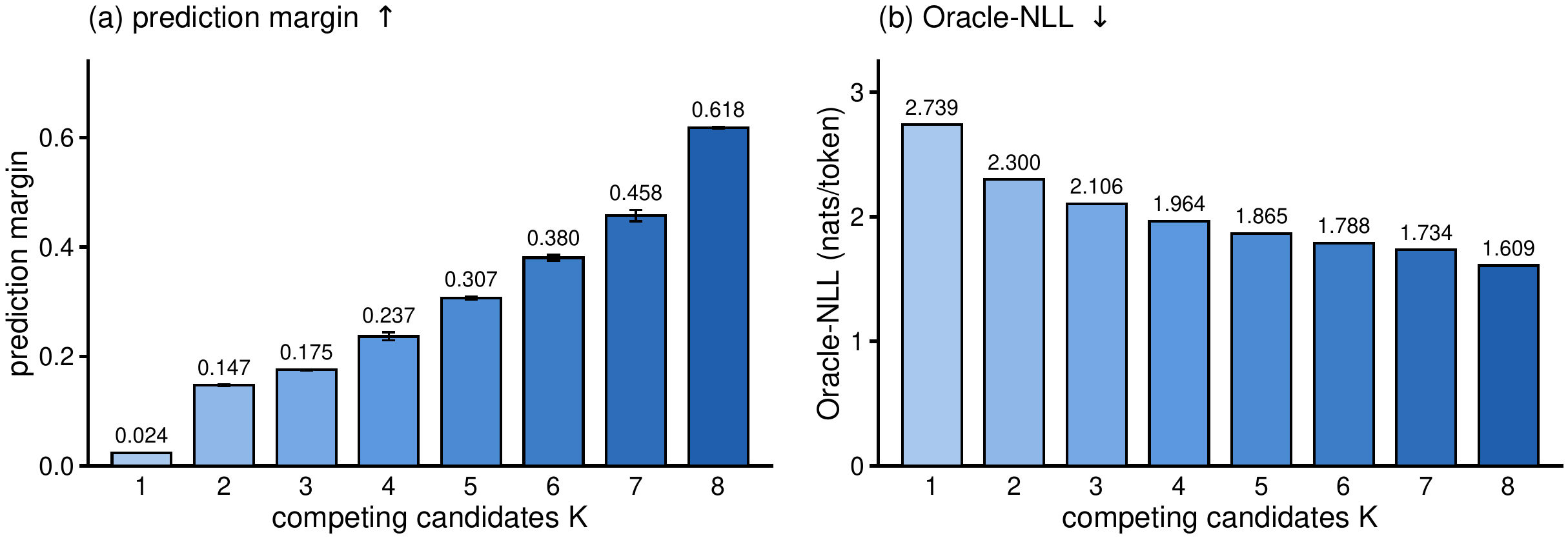}
\caption{\textbf{Effect of the number of candidates $K$.}
(a) \margin\ and (b) \oracleLoss\ of \maxk\ for
$K=1,\ldots,8$.
Means are over three seeds, and error bars are seed
standard deviations.}
\label{fig:k-effect}
\end{figure}

\paragraph{Number of candidates $K$.}
\label{sec:k-ablation}
Our main experiments have involved competition
among all $\Nexp$ experts.
We examine whether such full competition is necessary
to achieve specialization and high hindsight performance.
Fixing $M=1$ and varying $K$ from $1$ to $\Nexp$, we find that
increasing $K$ enlarges the \margin\ and reduces the
\oracleLoss\ (\cref{fig:k-effect}), as expected.

Even when $K$ is half the number of experts,
however, \methodname\ still achieves specialization and
substantially improves hindsight performance.
These results demonstrate that selective credit
assignment based on predictive loss remains effective
even when competition involves only a subset of experts.

\begin{figure}[h]
\centering
\includegraphics[width=\linewidth]{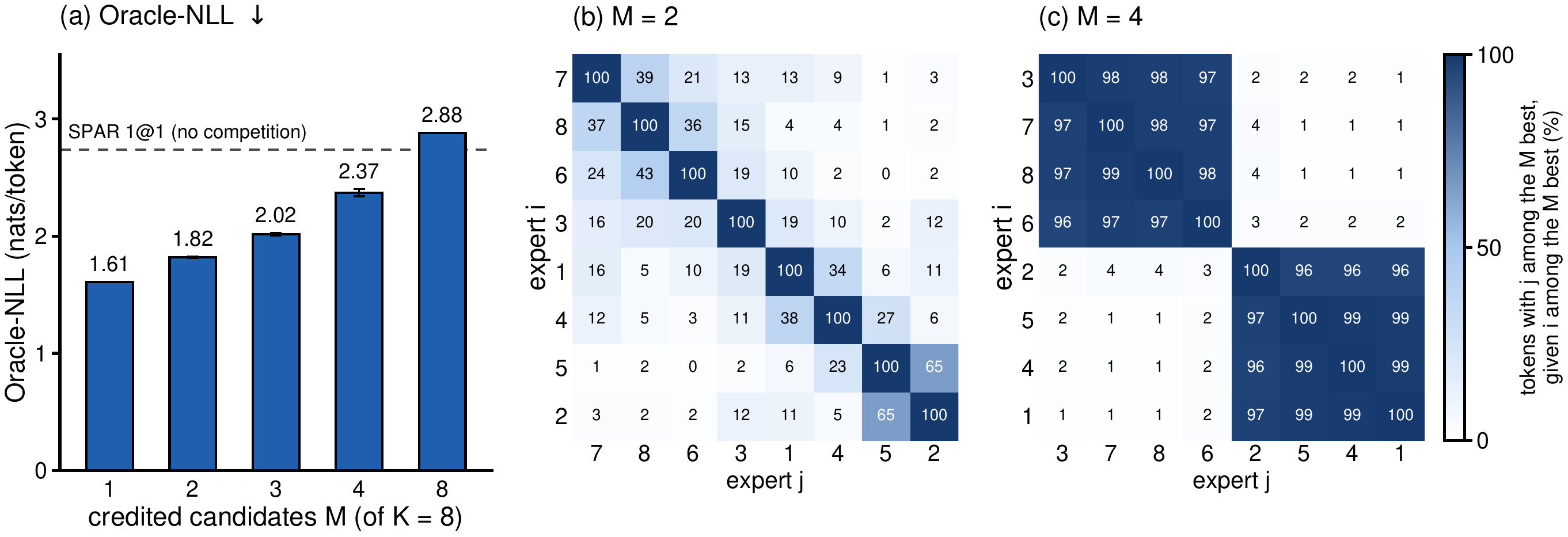}
\caption{\textbf{Effects of $M$ on hindsight
performance and expert coupling.}
(a) \oracleLoss\ for $M\in\{1,2,3,4,8\}$ at $K=8$.
Means are over three seeds, and error bars are seed
standard deviations.
The dashed line denotes \maxat{1}.
(b, c) Conditional probability that the trained expert $j$
ranks among the $M$ best trained experts given that expert $i$
does, for $M=2$ and $M=4$, respectively.}
\label{fig:m-ablation}
\end{figure}

\paragraph{Number of credited experts $M$.}
\label{sec:m-coupling}
Our experiments thus far have focused on $M=1$.
We now fix $K=8$ and vary $M\in\{1,2,3,4,8\}$.
We find that the \oracleLoss\ increases with $M$,
indicating a decline in hindsight performance
(\cref{fig:m-ablation}a).
Interestingly, at $M=2,3,4$, the experts
spontaneously organize into groups,
with specialization occurring at the group level
rather than at the individual level
(\cref{fig:m-ablation}b, c; \cref{app:m-ablation}).
We refer to this phenomenon, in which the same groups
of experts repeatedly rank among the $M$ best experts
across different tokens, as expert coupling.

We hypothesize that experts receiving training credit
on the same tokens become increasingly similar and
are consequently more likely to receive credit
together in subsequent updates.
We observe this coupling even when $K=4 < \Nexp=8$, so that not
all experts are compared each round (\cref{fig:additional-expert-coupling}b).
This coupling is also reflected in the \margin.
As $M$ increases, the margin between the best and
second-best experts, $\bar g_1$, narrows, whereas
the margin between the $M$-th and $(M+1)$-th best
experts, $\bar g_M$, remains large at $M=2,3,4$.
These results suggest that the choice of $M$
influences the granularity of specialization,
with larger $M$ favoring collective over individual
specialization.

\section{Discussion and Limitations}
\label{sec:discussion}
\label{sec:limits}

As we have demonstrated, we have succeeded in finding a set of specialized experts whose selection can substantially improve predictive performance.
A central question, however, is whether
this predictive potential can be realized
at inference time.

To investigate this question, we freeze the
trained experts and train a router on a separate
set of training data to predict the best expert
for each token using oracle assignments as
supervision.
Given the specialization of the experts, one might expect
the best expert to be identifiable from the
input. However, a linear router identifies the best
expert for only about 29\% of tokens.
Even with a nonlinear router based on an MLP,
we observe a similarly low selection accuracy
of about 36\% in a separate experiment.
This low selection accuracy, together with
the high cost of incorrect selections due to the large
\margin, prevents the router from recovering much of
the hindsight performance.
These results suggest that specialization in predictive
loss space does not necessarily imply separability in
hidden representation space.
In particular, the mapping from hidden representations
to the relative predictive competence of experts can
be difficult to learn.

What gives rise to this discrepancy?
We hypothesize that, in our current way of discovering the specialized experts, expert specialization
emerges through a chaotic process in which small
random perturbations in the initial parameters are
amplified unpredictably.
To investigate this hypothesis, we interpret
the winner-take-all credit assignment in
\cref{eq:select} as the low-temperature limit of
loss-based softmin credit assignment, following
annealed MCL~\citep{perera2024amcl}.

\begin{figure}[h]
\centering
\includegraphics[width=0.8\linewidth]{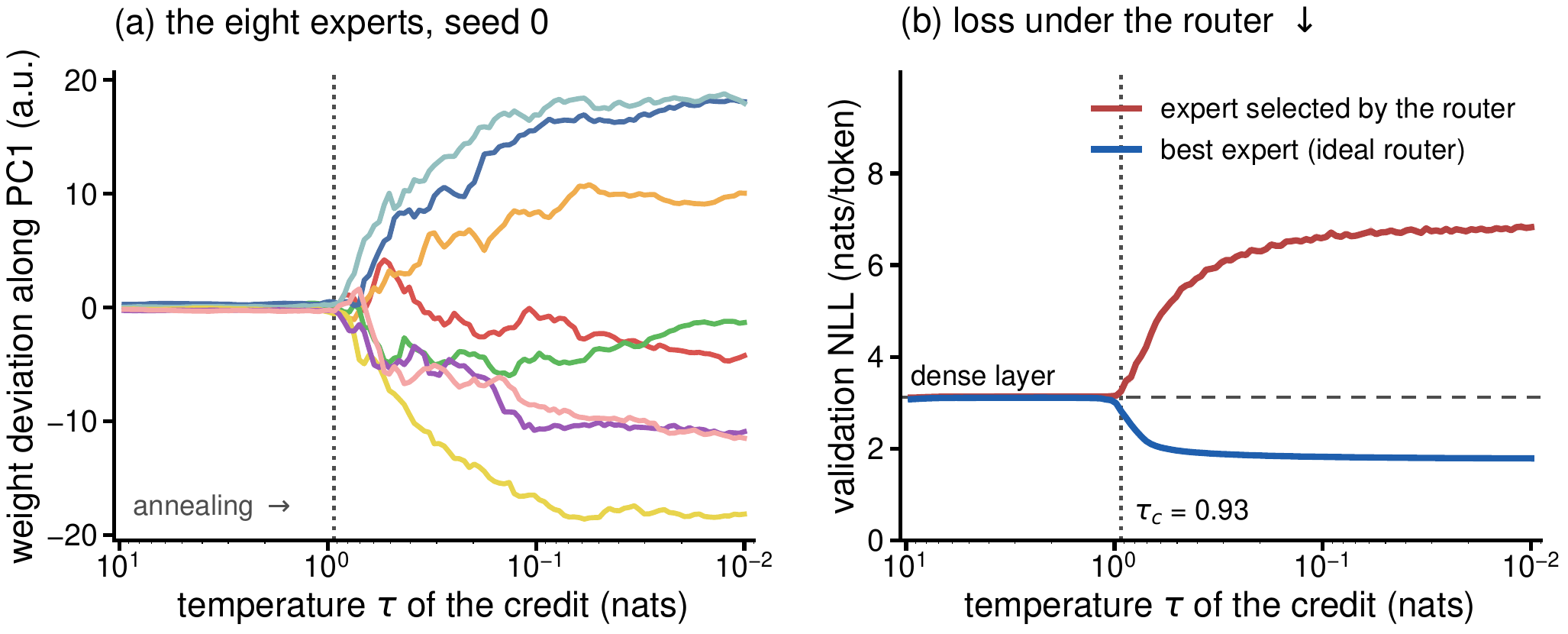}
\caption{\textbf{Expert bifurcation during
temperature annealing.}
The softmin temperature $\tau$ is annealed
from $10$ to $0.01$.
(a) Deviations of expert weights from their mean,
projected onto the first principal component.
(b) Validation NLL under MLP-based routing (red)
and oracle selection (blue).
Dotted lines indicate $\tau_c$.}
\label{fig:transition}
\end{figure}

\Cref{fig:transition}a visualizes the
evolution of expert parameters using PCA as the
temperature decreases during training.
The experts bifurcate below a critical temperature.
Interestingly, predictive performance under
MLP-based routing deteriorates abruptly at the same
temperature (\cref{fig:transition}b).
This phase-transition-like phenomenon suggests
a possible link between the bifurcation process
and the difficulty of identifying the best expert
at inference time.
We hypothesize that the resulting specialization
is strongly influenced by expert initialization
and the order of training samples.

Realizing the predictive potential of these
experts may therefore require controlling the
bifurcation process through expert initialization
or temperature scheduling to ensure that predictive
specialization is identifiable from hidden
representations.
We shall also note in the end that this problem of routability may also be distantly related to the phenomena discussed in \citet{geometryOFprompt}, which claims that the misalignment of the representation and the model's readout layer can cause conflict between model capacity and the deployable accuracy.

\section{Conclusion}
\label{sec:conclusion}

In conventional MoEs, experts often differ little in how well they predict a given token, indicating that they specialize only to a limited extent in terms of predictive performance. We therefore asked whether MoE training can produce a set of specialized experts worth selecting for better predictive performance.
Using \methodname, which assigns learning credit according to predictive performance, we showed that such expert sets can indeed be formed.
The resulting experts exhibit distinct predictive strengths, with different experts excelling on different tokens. When the best expert is selected in hindsight for each input, the set substantially outperforms expert sets trained with existing methods. These results can suggest that conventional MoEs have yet to realize much of the predictive benefit that specialization can offer.
How to realize this potential at inference time remains an open question, however.
We believe that expert specialization still offers substantial room for research and could be an important direction for improving the predictive capabilities of large language models.

\bibliographystyle{iclr2027_conference}
\bibliography{references}

\clearpage
\appendix
\crefalias{section}{appendix}
\section*{Overview of the Appendices}

The appendices are organized as follows.
In addition to the experimental details, we also discuss interesting properties of
our expert formation we observed in our analysis.

\begin{itemize}[leftmargin=*,itemsep=2pt,topsep=4pt]

\item \Cref{app:settings} details the training and
evaluation settings and the implementation of the
baseline methods.

\item \Cref{app:additional-results} presents additional
experiments on GPT-2, further analysis of expert
coupling, and the geometry of the learned experts,
including the effects of optimizer choice.

\item \Cref{app:path-vs-layer} describes the extension
of \methodname\ to multiple MoE layers and reports
the corresponding experimental results.

\item \Cref{app:compute} examines the computational
cost of expert formation.

\end{itemize}

\section{Experimental Setup}
\label{app:settings}

\subsection{Model Architecture}
\label{app:architecture}

We use pretrained SmolLM2-135M~\citep{allal2025smollm2} in our main experiments
and replace its final feed-forward layer (block 29)
with an MoE layer containing eight experts.
We freeze all parameters outside the MoE layer
and cache the inputs to this layer before training.

We initialize the experts by adding independent
Gaussian perturbations to the pretrained gate,
up-, and down-projection matrices.
The Frobenius norm of each perturbation is
$10^{-3}$ times that of the original matrix.
For each seed, \methodname, Joint MoE, and
Self-Routing start from identical expert weights.
Method-specific initializations are described
in \cref{app:baselines}.

\subsection{Training}
\label{app:training-settings}

\paragraph{Data.}
We use 100k documents from FineWeb-Edu~\citep{penedo2024fineweb}.
We split the documents by their SHA-256 content
hashes into expert training, router training,
validation, and test sets in proportions of
$70:15:7:8$.
The router training set is reserved for the
routability analysis in \cref{sec:discussion}.

\paragraph{Training settings.}
We train all methods on the same 10M input tokens,
using identical batches for each seed.
\Cref{tab:settings} summarizes the training
hyperparameters.

\begin{table}[h]
\centering
\caption{\textbf{Training hyperparameters.}}
\label{tab:settings}
\small
\begin{tabular}{ll}
\toprule
Parameter & Value \\
\midrule
Training steps & 3,125 \\
Batch size & 25 sequences \\
Sequence length & 128 \\
Input tokens per batch & 3,200 \\
Prediction targets per batch & 3,175 \\
Optimizer & AdamW \\
$(\beta_1,\beta_2)$ & $(0.9,0.95)$ \\
Weight decay & 0.1 \\
Peak learning rate & $3\times10^{-4}$ \\
Final learning rate & $3\times10^{-5}$ \\
Learning rate schedule & Cosine decay \\
Linear warmup steps & 100 \\
Gradient clipping threshold & 1.0 \\
Precision & FP32 \\
Random seeds & 0, 1, 2 \\
\bottomrule
\end{tabular}
\end{table}

\paragraph{Optimization.}
In \methodname, each expert has its own AdamW
optimizer, and gradient clipping is performed
independently for each expert.
For the baselines, we clip the global gradient
norm over all trainable parameters.

\FloatBarrier

\subsection{Baseline Implementations}
\label{app:baselines}

We follow the notation of \cref{sec:setup-model},
where $h$ is the normalized feed-forward input
and $f_{\theta_e}(h)$ is the output of expert $e$.

\paragraph{Joint MoE.}
We jointly train the experts and a bias-free linear
top-2 router initialized from $\mathcal{N}(0,0.02^2)$.
The routing probabilities of the selected experts
are renormalized to sum to one.
We use the load-balancing loss of
\citet{fedus2021switch} with a coefficient of 0.01,
counting only the top-1 expert for each token.

\paragraph{DeepSeekMoE.}
Following \citet{dai2024deepseekmoe}, we add a
shared expert to Joint MoE.
The shared expert processes every token, and its
output is added to the routed expert mixture.
We initialize the shared expert with the pretrained
feed-forward weights and the routed experts as
in Joint MoE, except that their down-projections
are set to zero.
The initial MoE output thus matches that of the
pretrained layer.
We train all experts and use the same router and
load-balancing loss as Joint MoE.

\paragraph{Self-Routing.}
Self-Routing~\citep{mohamud2026selfrouting}
uses the input representation itself for routing.
We take the last eight coordinates of $h$ as
routing scores and apply softmax to the two
largest scores to obtain the routing weights.
We train only the experts, without an auxiliary
loss.
Since the preceding layers are frozen, expert
assignments remain fixed throughout training.

\paragraph{Autonomy-of-Experts (AoE).}
Following \citet{lv2025aoe}, we factorize the
gate projection of each expert as
\begin{equation}
    W_{\mathrm{gate}}^e=(A_eB_e)^\top,
\end{equation}
where $A_e\in\mathbb{R}^{576\times576}$ and
$B_e\in\mathbb{R}^{576\times1536}$.
We initialize the factors using an exact SVD
of the pretrained gate matrix and perturb both
factors and the up- and down-projections as
described in \cref{app:architecture}.

During the training of the expert, the routing score of expert $e$ is
\begin{equation}
    s_e(h)=\|A_e^\top h\|_2.
\end{equation}
We select the top two experts and apply softmax
to their scores to obtain the routing weights.
We use the same load-balancing loss as Joint MoE,
but count both selected experts and compute
routing probabilities from the softmax over
all expert scores.

\paragraph{Routing-Free MoE.}
Following \citet{liu2026routingfree}, we use
the same gate factorization as AoE, but with
$A_e\in\mathbb{R}^{576\times36}$ and
$B_e\in\mathbb{R}^{36\times1536}$.
Both factors are initialized independently from
$\mathcal{N}(0,0.02^2)$.
The up- and down-projections are initialized
as described in \cref{app:architecture}.

The activation score of expert $e$ is
\begin{equation}
    s_e(h)=u\,a_e\|A_e^\top h\|_2-b_e,
\end{equation}
where $a_e$ and $b_e$ are learnable scalars
initialized to $1$ and $10^{-6}$, respectively,
and trained without weight decay.
We set $u$ so that the mean score on the first
batch is $1/\Nexp$.

All experts with $s_e(h)\geq0.01$ are activated,
yielding the MoE output during the training
\begin{equation}
    \sum_{e:\,s_e(h)\geq0.01}
    s_e(h)f_{\theta_e}(h).
\end{equation}

We use the mean of the expert-wise and token-wise
balancing losses, with a coefficient $\lambda$
initialized to $10^{-10}$.
We multiply $\lambda$ by 1.02 when the activation
rate exceeds 0.25 and divide it by 1.02 when
the rate falls below 0.25, with an upper bound
of 1.
The test activation rate ranges from 0.28 to 0.33
across the three seeds.

\subsection{Evaluation}
\label{app:evaluation}

We evaluate each expert individually to compute the predictive loss in
\cref{eq:loss}.
For DeepSeekMoE, the shared expert remains active.
For Routing-Free MoE, the activation weights are not normalized during the training.
We therefore rescale
each expert's output by the total activation
weights of all experts, and then evaluate
the experts individually.

\paragraph{Next-token prediction.}
We use 100 validation sequences and 400 test
sequences of length 128, yielding 12,700 and
50,800 prediction targets, respectively.

\paragraph{Multiple-choice questions.}
We evaluate 17,195 questions from the six
benchmarks in \cref{sec:eval-settings}
in a zero-shot setting.
The maximum sequence length is 512 tokens,
and no examples are truncated.
We determine the expert assignment as
\begin{equation}
    e_t^* =
    \begin{cases}
        \displaystyle\arg\min_e \mathcal{L}_{t,e}^*,
        & t \leq T^*, \\[6pt]
        \displaystyle\arg\min_e
        \sum_{\tau=1}^{T^*}\mathcal{L}_{\tau,e}^*,
        & t > T^*.
    \end{cases}
    \label{eq:mc-assignment}
\end{equation}

As defined in \cref{eq:mc-assignment}, we select the best expert at each token position
of the correct answer and use the same expert
assignments to evaluate all answer choices.
For choices longer than the correct answer,
we assign the remaining positions to the expert
with the lowest total loss on the correct answer.

We evaluate each answer choice using its
log-likelihood normalized by character length
(\texttt{acc\_norm}), except for Winogrande,
where we use the unnormalized log-likelihood
(\texttt{acc}).
We report the macro-average hindsight accuracy
across the six benchmarks.

\FloatBarrier

\section{Additional Experimental Results}
\label{app:additional-results}

\subsection{Experiments on GPT-2}
\label{app:gpt2}

In the main text, we demonstrated using
SmolLM2-135M that a set of experts can achieve high
predictive performance through specialization.
However, this finding has so far been limited to
a single model.
Here, we examine whether it also holds for GPT-2.

\paragraph{Experimental setup.}
We replace the feed-forward layer of the
final Transformer block in pretrained GPT-2 (124M)
with an MoE layer comprising $\Nexp=8$ experts.
Unlike SmolLM2, GPT-2 uses a GELU-based feed-forward
architecture.
We therefore exploit the decomposition
$\mathrm{GELU}(z)=z\Phi(z)$, initializing both the
gate and up-projections from the pretrained input-projection and training them independently.
Apart from using the GPT-2 tokenizer, we follow
the experimental settings in \cref{app:settings}.
We use Joint MoE top-2 and DeepSeekMoE top-2
as baselines.

\begin{figure}[h]
\centering
\includegraphics[width=\linewidth]{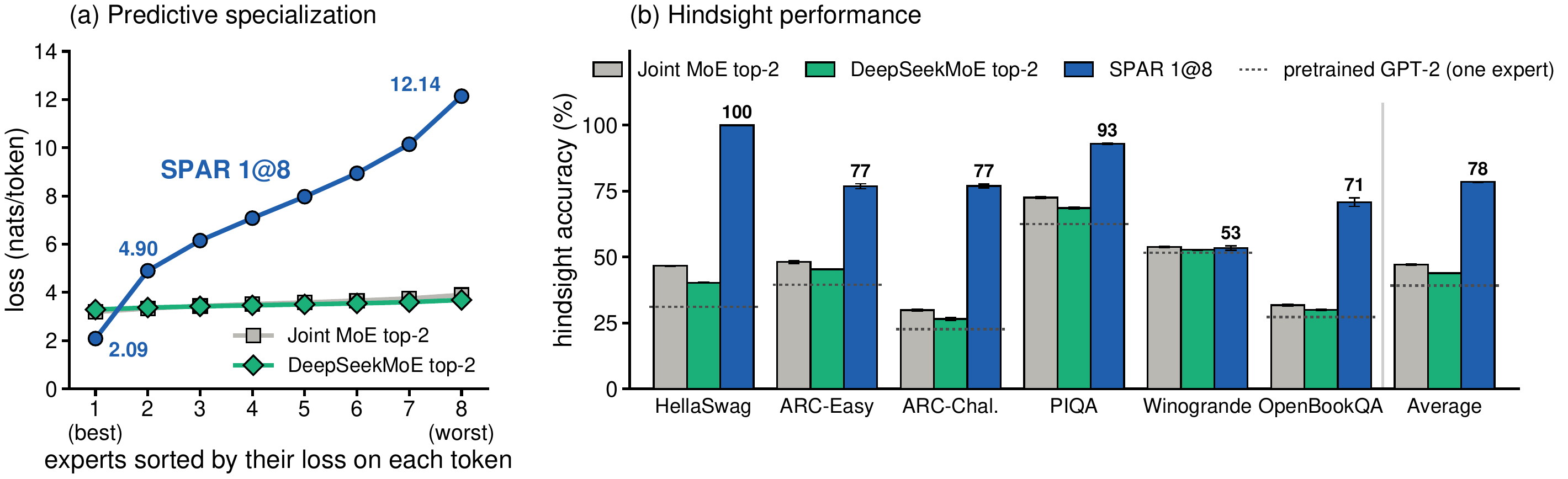}
\caption{\textbf{Predictive specialization and
hindsight performance on GPT-2.}
(a) Mean predictive loss of the $r$-th best expert
on each token.
(b) Zero-shot hindsight accuracy on six
multiple-choice benchmarks and their macro-average.
Results are averaged over three seeds.}
\label{fig:gpt2-results}
\end{figure}

\paragraph{Experimental results.}
As with SmolLM2-135M, the experts formed
by \maxat{8} exhibit substantially greater differences
in token-level predictive loss than those trained
jointly with a router (\cref{fig:gpt2-results}a).
Their \margin\ is approximately 12 times that of
Joint MoE top-2, without any winner collapse.
Relative to the same baseline, their \oracleLoss\
is 35\% lower.
They also achieve a macro-average hindsight accuracy
of 78.5\% on downstream tasks
(\cref{fig:gpt2-results}b).
These results suggest that a set of specialized
experts with strong predictive capabilities can be
formed irrespective of the model choice.

\FloatBarrier

\subsection{Additional Results on Expert Coupling}
\label{app:m-ablation}

In the main text, we showed that \textit{expert
coupling} emerges when competition involves all
experts and $M$ is a divisor of $K$.
Here, we examine whether expert groups also form
when $M$ does not divide $K$ and, if so, how
they are structured.
We further investigate whether expert coupling
emerges when only a randomly sampled subset of
experts participates in each competition
($K<\Nexp$).

\begin{figure}[h]
\centering
\includegraphics[width=0.75\linewidth]{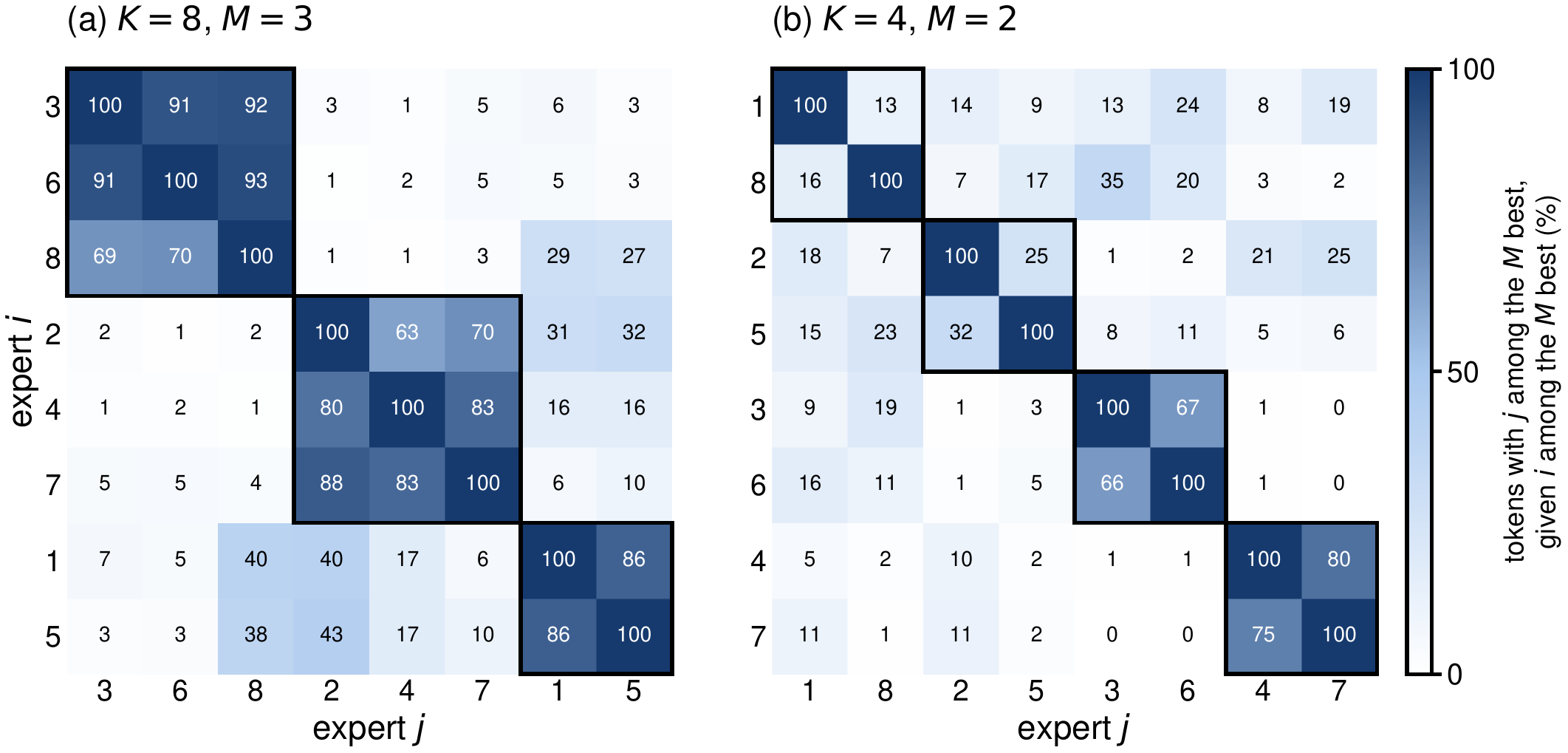}
\caption{\textbf{Expert coupling under different
competition settings.}
(a) $K=8$, $M=3$.
(b) $K=4$, $M=2$.
Each entry $(i,j)$ represents the percentage of
tokens for which expert $j$ ranks among the $M$
best experts in terms of predictive loss, given
that expert $i$ also ranks among them.
Experts are reordered to highlight the group
structure, with black boxes indicating the
identified groups.}
\label{fig:additional-expert-coupling}
\end{figure}

\paragraph{Expert coupling when $M$ does not divide $K$.}
With $K=8$ and $M=3$, the eight experts
form two groups of three and one group of two
(\cref{fig:additional-expert-coupling}a).
The two experts in the latter group tend to rank
among the three best experts alongside an expert
from another group.
This result suggests that expert groups can emerge
even when $M$ does not divide $K$, and that their
sizes need not be uniform or equal to $M$.

\paragraph{Expert coupling under partial competition.}
With $K=4$ and $M=2$, expert coupling
also emerges, although its strength varies
considerably across expert pairs
(\cref{fig:additional-expert-coupling}b).
This result suggests that expert coupling can emerge
even when the set of competing experts varies
randomly across competitions.

\FloatBarrier

\subsection{Geometry of Experts}
\label{app:geometric-properties}

Unlike methods that explicitly encourage orthogonality
or output diversity among experts (\cref{sec:related}),
\methodname\ forms experts through competition on
the predictive loss.
Here, we examine the geometry of the resulting experts, especially in the light of the effect of the choice of $K$ and $M$.
In this investigation, we also experimented on \methodname\ together with the strategy of DeepSeekMoE~\citep{dai2024deepseekmoe}. In other words, both at the training and at evaluation, we chose the best partner expert to the common, shared expert.

\begin{figure}[h]
\centering
\includegraphics[width=0.8\linewidth]
{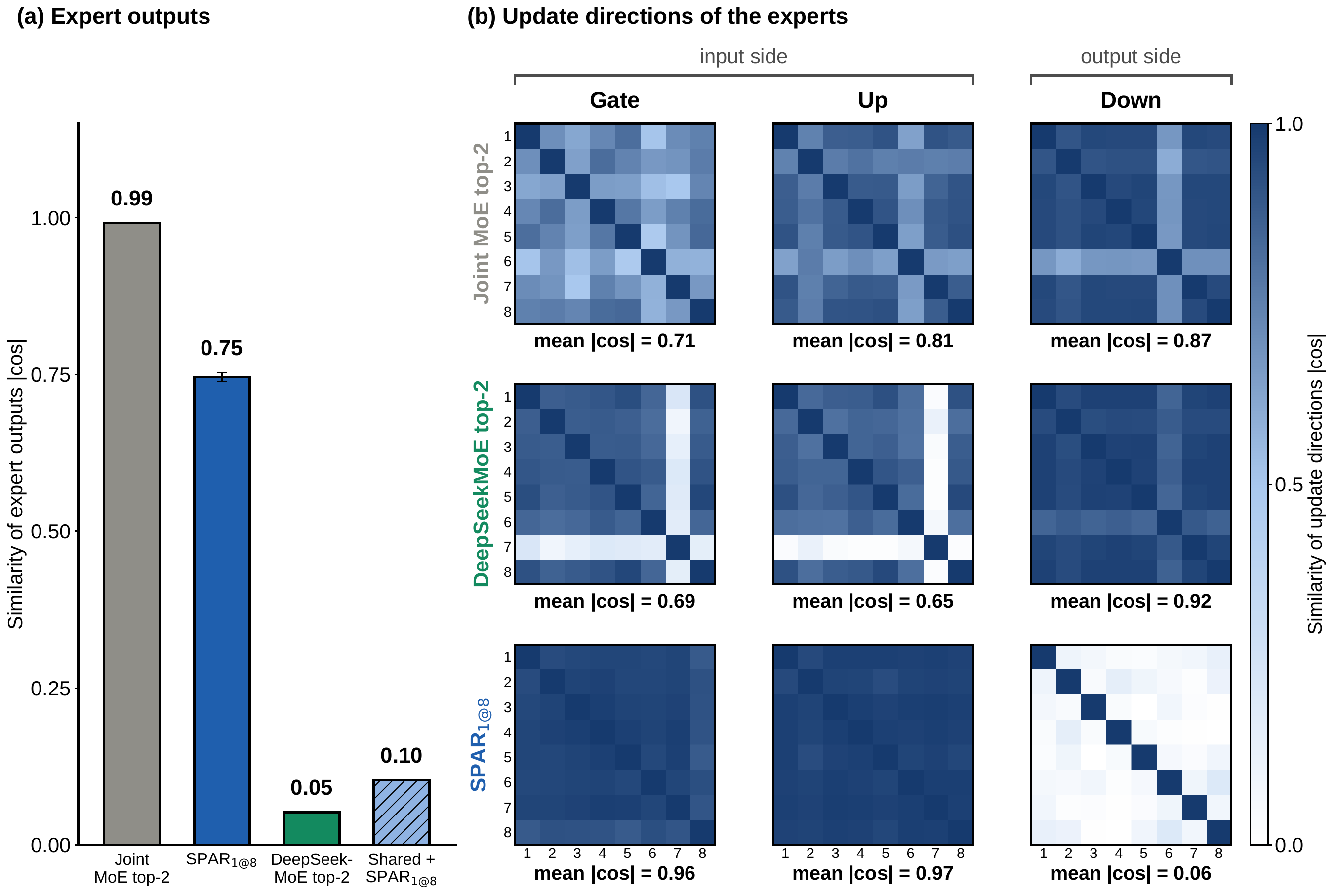}
\caption{\textbf{Geometry of the trained experts.}
(a) Mean absolute cosine similarity between
expert outputs.
(b) Absolute cosine similarity between the
dominant weight update directions of experts.}
\label{fig:geometric-properties}
\end{figure}

\paragraph{Output similarity.}
The mean absolute cosine similarity between expert
outputs decreases as $K$ increases.
The experts formed by \maxat{8} also produce less
similar outputs than those formed by Joint MoE
top-2 (\cref{fig:geometric-properties}a).
We note that, output similarity is affected more by the presence of the common expert; both the DeepSeekMoE and DeepSeekMoE+\methodname\ yield significantly lower cosine similarity than the expert formation without the common-shared expert.

\paragraph{Update directions of the experts.}
We also examine how the expert weights change
during training.
Let $\Delta W=W_{\mathrm{trained}}-W_{\mathrm{init}}$
denote the change in a weight matrix.
We compare the leading right singular vectors of
$\Delta W_{\mathrm{gate}}$ and $\Delta W_{\mathrm{up}}$
to examine the input side, and the leading left
singular vectors of $\Delta W_{\mathrm{down}}$
to examine the output side.

With AdamW, the input-side directions remain
highly aligned across experts regardless of $K$.
On the output side, however, their mean absolute
cosine similarity decreases from 0.93 at $K=1$
to 0.08 at $K=8$ (\cref{tab:optimizer-geometry}).
We observe a similar contrast when comparing
\maxat{8} with Joint MoE top-2
(\cref{fig:geometric-properties}b).
The presence of common-shared experts, on the other hand,
does not seem to affect the update direction in the way that \methodname\ does.
Although it cannot be conclusive on its own, it is an interesting observation because only \methodname\ is achieving strong hindsight performance, while also being the only one featuring highly orthogonal update direction on the output-side weight-matrix.

\paragraph{Effect of the optimizer.}
We compare AdamW with Muon, which orthogonalizes
matrix updates, at $M=1$ and $K\in\{1,8\}$.
We select the learning rate for each setting
based on validation \oracleLoss.

Without competition ($K=1$), Muon produces
much less aligned output-side directions than
AdamW, but their prediction margins are similarly
small.
With competition ($K=8$), both optimizers produce
less aligned directions and large prediction
margins (\cref{tab:optimizer-geometry}).

\begin{table}[h]
\centering
\caption{\textbf{Output-side update similarity and \margin\
under AdamW and Muon.}
Update similarity is the mean pairwise absolute
cosine similarity between the leading left singular
vectors of down-projection updates.
Results are averaged over three seeds.}
\label{tab:optimizer-geometry}
\small
\begin{tabular}{lcccc}
\toprule
& \multicolumn{2}{c}{$K=1$}
& \multicolumn{2}{c}{$K=8$} \\
\cmidrule(lr){2-3}
\cmidrule(lr){4-5}
Optimizer
& Update similarity & \margin
& Update similarity & \margin \\
\midrule
AdamW & $0.93\pm0.00$ & $0.050\pm0.000$ & $0.08\pm0.00$ & $0.605\pm0.003$ \\
Muon  & $0.14\pm0.04$ & $0.058\pm0.000$ & $0.07\pm0.01$ & $0.599\pm0.000$ \\
\bottomrule
\end{tabular}
\end{table}

These results show that geometric separation
can emerge through competition on predictive loss,
but geometric separation alone does not necessarily
lead to predictive specialization.

\FloatBarrier
\section{Extension of \texorpdfstring{\methodname}{SPAR M@K} to Multiple MoE Layers}
\label{app:path-vs-layer}

In the main text, we consider \methodname\
with a single MoE layer in the final Transformer block
(\cref{sec:alg-credit}).
Here, we extend the method to multiple MoE layers
and present the corresponding experimental results.
In this extension, we need to design the optimization across layers.
Both at training time and at evaluation time, we can consider expert assignments locally at each layer or globally across layers.

\subsection{Training and Evaluation}

\begin{figure}[h]
\centering
\includegraphics[width=\linewidth]{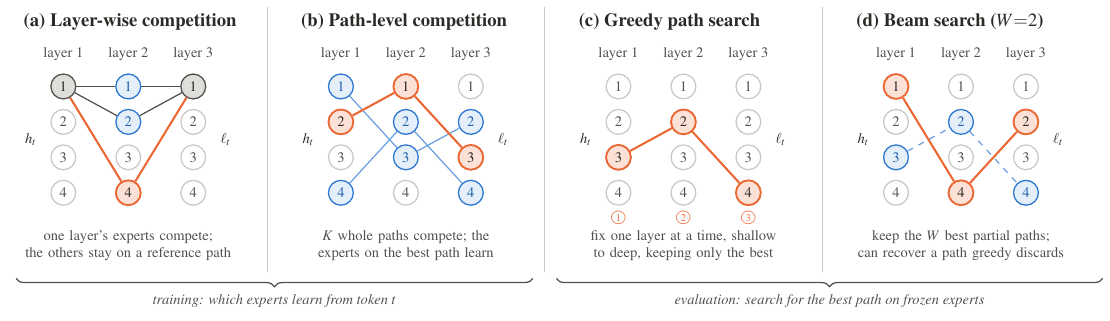}
\caption{\textbf{Overview of the multi-layer extension of \methodname.}
(a) Layer-wise optimization compares candidate experts within the target layer while the other layers are held fixed.
(b) Path-level optimization compares candidate routing paths spanning all layers.
(c) Greedy search selects the locally optimal expert one layer at a time.
(d) Beam search maintains multiple partial paths.
Blue marks the candidates, orange marks the credited candidate in (a, b) and the returned path in (c, d), and gray marks the layers held fixed.}
\label{fig:paths}
\end{figure}

\Cref{fig:paths} illustrates the training and evaluation procedures.

\paragraph{Training.}
We consider two approaches: layer-wise and
path-level optimization.
In layer-wise optimization, we first select
a target layer for credit assignment and hold expert
assignments in all other layers fixed.
We then select and update the expert in the target layer achieving the lowest
predictive loss in the final output (\cref{fig:paths}a).
All layers are optimized by successively changing
the target layer.
In path-level optimization, we randomly sample $K$ routing paths spanning all layers and select the path with the lowest predictive loss (\cref{fig:paths}b). Training credit is then assigned to the experts along the selected path. This approach accounts for cross-layer expert combinations while requiring only $K$ candidate forward passes for the search, regardless of the number of layers.

\paragraph{Evaluation.}
We similarly consider two approaches: greedy search and beam search.
At each layer $\ell$, greedy search selects the expert that minimizes the predictive loss at the final output while fixing the expert choices at layers $j > \ell$ the same as for the selections made for the previous token position.

Beam search, in contrast, maintains multiple candidate paths throughout the search, allowing performance to be evaluated while accounting for cross-layer expert combinations (\cref{fig:paths}d). These approaches provide different trade-offs between search cost and the extent to which cross-layer expert combinations are considered.

\subsection{Experimental Results}
\label{app:multilayer-results}

\begin{figure}[h]
\centering
\includegraphics[width=\linewidth]{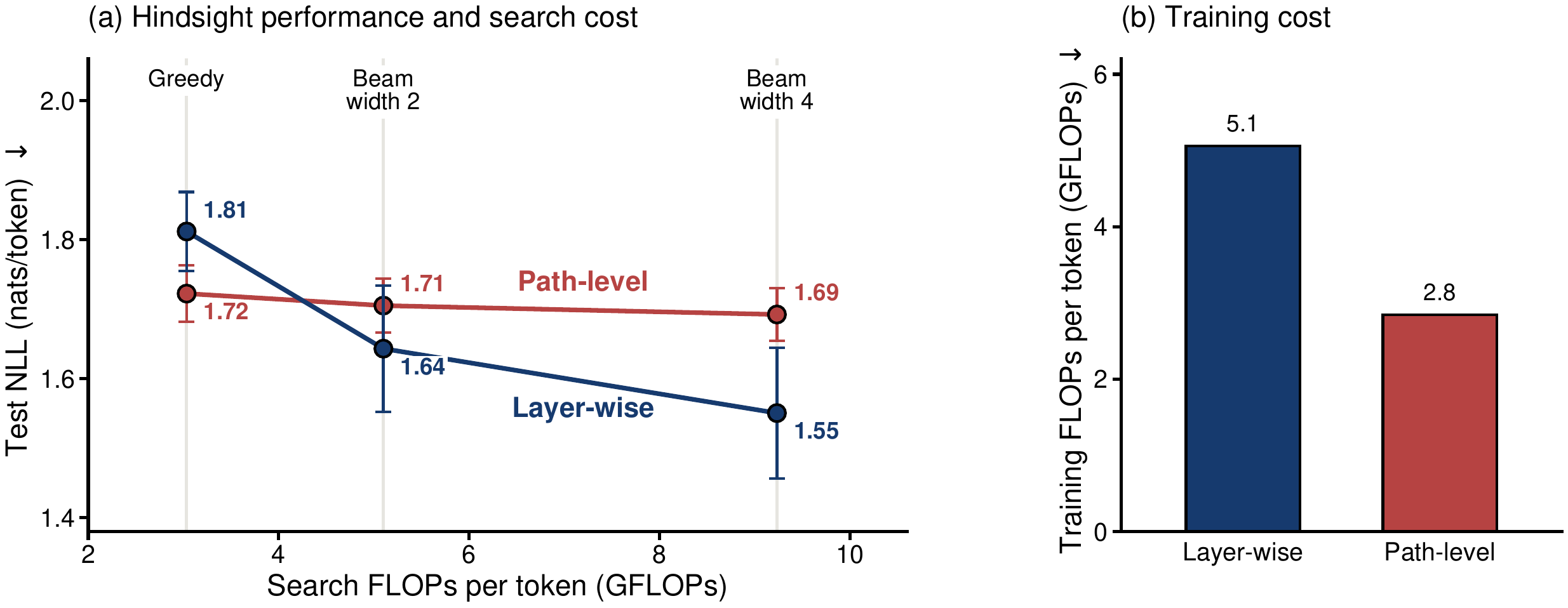}
\caption{\textbf{Hindsight performance and computational
cost in multi-layer MoEs.}
(a) Test NLL as a function of search FLOPs per token.
(b) Training FLOPs per token.
Both methods use four MoE layers (blocks 26--29),
$K=8$, and 50M training tokens.
Error bars indicate standard deviations across three seeds.}
\label{fig:path-vs-layer}
\end{figure}

We investigate whether a set of specialized
experts with strong predictive capabilities, such as
those obtained in the single-layer setting in the main
text, can also be formed across multiple MoE layers.
We compare layer-wise and path-level optimization
with identical expert initialization, data order,
and optimizer settings.
Both optimization methods achieve high hindsight
performance (\cref{fig:path-vs-layer}a), suggesting
that the predictive gains attainable through expert
specialization are not limited to a single MoE layer.

For completeness, we also report the computational cost of searching for specialized experts in multi-layer MoEs.
Interestingly, the extent to which a broader search
improves hindsight performance differs substantially
between the two training methods.
Although path-level optimization yields better hindsight
performance under greedy search, layer-wise optimization
benefits substantially more from increasing the beam
width and ultimately achieves better performance.
The computational cost of expert formation also differs:
path-level optimization requires approximately half
as many training FLOPs as layer-wise optimization
(\cref{fig:path-vs-layer}b).
These results suggest that exploiting expert
specialization in multi-layer MoEs requires not
only forming a strong set of experts but also
efficiently identifying effective combinations
of experts across layers.

\FloatBarrier

\section{Computational Cost}
\label{app:compute}

While our investigation into specialized
experts has yet to yield a practical MoE system for deployment,
for completeness, we report the computational cost
incurred in finding such a set of experts through
competition.
Unlike conventional MoEs, which evaluate
only the experts selected by the router, our
training procedure evaluates $K$ candidate experts
before assigning training credit.
For a fixed $M$, the training FLOPs thus grow
linearly with $K$.
As shown in \cref{tab:compute}, \maxat{8} requires
4.5 times as many FLOPs as Joint MoE top-2 in
our single-layer experiments.
These counts exclude the computation of cached
representations from preceding layers.
The reported cost is negligible compared to the
estimated pretraining cost of SmolLM2-135M
(less than 0.001\%).

\begin{table}[h]
\centering
\caption{\textbf{Training FLOPs per token for Joint MoE
top-2 and \maxk\ at different values of $K$.}}
\label{tab:compute}
\small
\begin{tabular}{lrrrr}
\toprule
& \multicolumn{3}{c}{MFLOPs per token} & \\
\cmidrule(lr){2-4}
Method & Forward & Backward & Total & Relative cost \\
\midrule
Joint MoE top-2 & 67.2 & 70.8 & 138.0 & $1.00\times$ \\
\midrule
\maxat{1} & 123.9 & 63.7 & 187.6 & $1.36\times$ \\
\maxat{2} & 185.8 & 63.7 & 249.5 & $1.81\times$ \\
\maxat{4} & 309.7 & 63.7 & 373.4 & $2.70\times$ \\
\maxat{8} & 557.4 & 63.7 & 621.1 & $4.50\times$ \\
\bottomrule
\end{tabular}
\end{table}

\textbf{Parallelization: } The additional computation can, however, be
parallelized across experts.
Conventional top-2 MoEs compute the loss after
aggregating expert outputs, whereas we compute
each expert's loss independently.
With shared parameters frozen and input
representations replicated across devices,
credit assignment requires only the exchange
of scalar losses.

\FloatBarrier

\end{document}